\documentclass[letterpaper,10pt,conference]{ieeeconf}
\IEEEoverridecommandlockouts
\usepackage{times}

\usepackage{multicol}
\usepackage[bookmarks=true,hidelinks,pdfusetitle]{hyperref}
\hypersetup{pdfauthor={Ajay Suresha Sathya and Justin Carpentier},pdfkeywords={Dynamics, Simulation and Animation, Legged Robots, constrained forward dynamics}}

\usepackage{graphicx}
\usepackage{xcolor}
\usepackage[noend]{algorithmic}
\usepackage{amsmath}
\usepackage{amssymb}
\usepackage{subcaption}
\usepackage{cite}
\usepackage{cleveref}
\usepackage{pgf}
\usepackage{makecell}
\usepackage{tabularx,booktabs}
\newcolumntype{C}{>{\centering\arraybackslash}X}
\usepackage{placeins}

\newcommand{\pkg}[1]{\textsc{#1}}

\newcommand{\NativeMiniFloatingStanceSpeedup}{1.94\times}
\newcommand{\NativeCassieFloatingStanceSpeedup}{1.56\times}
\newcommand{\NativeCassieFloatingMeanIterations}{4.5}
\newcommand{\NativeCassieFloatingMaxIterations}{8}
\newcommand{\NativeRobotTimingTable}{%
\setlength{\tabcolsep}{1.6pt}%
\begin{tabular*}{\columnwidth}{@{\extracolsep{\fill}}lrrrrrr@{}}
\toprule
Robot & $n/n_f$ & LCE-LCABA & Proj. & LCABA & proxLTL & Ratio \\
\midrule
MC & 30/18 & 4.702 & 10.178 & 9.124 & 14.488 & $1.94\times$ \\
Cassie & 26/16 & 4.985 & 8.553 & 7.753 & 13.414 & $1.56\times$ \\
\bottomrule
\end{tabular*}%
}

\newcommand{\MixedMedianSpeedup}{2.12\times}
\newcommand{\MixedProjectedMedian}{1.91\times}
\newcommand{\MixedFastestMedian}{1.89\times}

\begin{document}

\title{Accelerating the Loop-Constrained Articulated Body Algorithm with Local Constraint Embedding}

\author{Ajay Suresha Sathya$^{1,2}$ and Justin Carpentier$^{1}$ 
  \thanks{$^{1}$ Inria and Département d’Informatique de l’École Normale Supérieure, PSL Research University in Paris, 75013 Paris, France. {\tt
        \href{mailto:ajay.sathya@inria.fr}{ajay.sathya@inria.fr}
         \href{mailto:justin.carpentier@inria.fr}{justin.carpentier@inria.fr}}}
         \thanks{$^{2}$ Department of Aeronautics and Astronautics, Stanford University, USA. {\tt
        \href{mailto:ajay.sathya@stanford.edu}{ajay.sathya@stanford.edu}}}
}
\maketitle

\begin{abstract}
Gears and four-bar linkages impose local kinematic constraints, while contact with the ground can couple joints across an entire robot.
This work introduces LCE-LCABA, a recursive forward dynamics algorithm that combines local constraint embedding (LCE) with the loop-constrained articulated body algorithm (LCABA).
We derive the recursion from Gauss' principle of least constraint on a tree of aggregate links.
Independent coordinates within each aggregate link satisfy the embedded constraints by construction.
The same recursion enforces long-range constraints implicitly through proximal iterations and propagates the resulting inertial couplings within and between aggregate links.
Across 35 scenarios with both local and long-range loops, our single-threaded C++ implementation in Pinocchio achieves median speedups of $\MixedMedianSpeedup$ over fully implicit LCABA and $\MixedProjectedMedian$ over a dense projected solver.
In stance, embedding Mini Cheetah's gears and Cassie's leg linkages yields speedups of $\NativeMiniFloatingStanceSpeedup$ and $\NativeCassieFloatingStanceSpeedup$ over LCABA, respectively.
\end{abstract}


\section{Introduction}\label{sec:introduction}

Efficient rigid body dynamics algorithms~\cite{featherstone2014rigid} are crucial for fast simulation of robotic systems and for enabling modern computationally intensive control frameworks such as model predictive control (MPC)~\cite{rawlings2017model} and reinforcement learning (RL)~\cite{Sutton2018}. A few existing simulators such as \pkg{MuJoCo}~\cite{todorov2014convex}, \pkg{Kamino}~\cite{tsounis2026kamino} and \pkg{Pinocchio}~\cite{carpentier2021proximal} support \textit{internal} loop constraints. Internal loops, which do not contain a ground link, are prevalent in many robotic systems~\cite{cassie_agility,kangaroo_pal} due to their improved mechanical properties. Internal loops can also form dynamically during operation, e.g., during dual-arm manipulation. Additionally, properly accounting for submechanisms such as gears and belts involves modeling them as internal loops~\cite{jain1990recursive}.

Constrained dynamics algorithms (CDAs) can be categorized based on whether they are recursive or operate on the joint-space formulation. Joint-space algorithms are typically easier to implement. Dense solvers in joint-space exhibit cubic complexity in both the number of spanning-tree degrees of freedom (DoFs) $n$ and the constraint dimension $m$. The joint-space algorithms can exploit the branching-induced sparsity in the joint-space inertia matrix (JSIM)~\cite{featherstone2005efficient} and the constraint Jacobian~\cite{featherstone2010exploiting} to obtain a reduced complexity of $O(nd^2 + md^2 + m^2d + m^3)$, where $d$ is the kinematic tree depth. The sparsity-exploiting joint-space algorithms were extended to the internal loop case in~\cite{carpentier2021proximal}.  In contrast, recursive algorithms for mechanisms with internal loops~\cite{otter1987algorithm,bae1987recursive} have a reduced-order computational complexity of $O(n + m^2d + m^3)$. For kinematic trees with external constraints, recent work~\cite{sathya2024cABA} derived constrained ABA and proxPV using proximal-point iterations~\cite{carpentier2021proximal}. The loop-constrained articulated body algorithm (LCABA) and the proximal variant of the algorithm of Brandl, Bae and others (proxBBO)~\cite{sathya2025LCABA} use the proximal dynamics formulation~\cite{carpentier2021proximal} to handle singular configurations efficiently.
For robots with limited loop coupling, LCABA can achieve $O(n + m)$ complexity per iteration, where two loops are coupled if they share a joint.

The algorithms mentioned so far use an implicit constraint formulation, where the motion constraints are enforced via additional constraint equations that must be satisfied together with the dynamics equations relating force and acceleration. An alternate constraint formulation uses \textit{independent} coordinates which parametrize motions satisfying the constraints. This approach projects the system dynamics onto the independent coordinates and solves this smaller system. Jain~\cite{jain2009recursive} proposed local constraint embedding (LCE), which embeds closed chains locally to obtain a tree of aggregate links. Applying the articulated body algorithm (ABA)~\cite{featherstone1983calculation,featherstone2014rigid} to this tree using the equivalent operators gives LCE-ABA.

LCE-ABA and LCABA have complementary strengths. LCE-ABA is particularly efficient for local loops, but embedding a `global' loop spanning a number of links proportional to $n$ can lead to a large, dense solve within one aggregate link. LCABA is efficient for global loops by retaining and exploiting the spanning-tree structure, but it also treats local loops implicitly. In practice, robots need to deal with a mix of local and global loops due to submechanisms and environmental interactions, respectively. For example, embedding Mini Cheetah's 12 gear constraints preserves rotor--link coupling and reduces the floating-base system from 30 to 18 DoFs before the four bilateral foot contacts are imposed implicitly.

Recursive forward dynamics algorithms have largely treated explicit and implicit loop constraints separately. Earlier work~\cite{chignoli2023recursive,sathya2025LCABA} suggested combining them in their future work section. To our knowledge, LCE-LCABA is the first algorithm to unify explicit local constraint embedding and implicit loop closure in a single articulated body recursion.

Our derivation builds on the common formulation of LCE-ABA and LCABA~\cite{chignoli2023recursive,sathya_constrained_dynamics,sathya2025LCABA} under Gauss' principle of least constraint (GPLC)~\cite{gauss1829neues,udwadia1996}. In the GPLC approach, eliminating a neighboring aggregate link can couple two links within the same aggregate link. The articulated inertia of that aggregate then results off-diagonal blocks absent in LCE-ABA, requiring a non-trivial extension. Our recursive algorithm also avoids forming the global projected inertia matrix or constraint Jacobians.

In the absence of implicit constraints, LCE-LCABA reduces to the existing LCE-ABA. The computational savings provided by LCE-ABA resulting from an efficient implementation remains an open question as prior implementation~\cite{chignoli2023recursive} in \texttt{generalized\_rbda} only benchmarked LCE-ABA's operation counts and not computational timings. 

\smallbreak
The paper makes the following primary contributions:
\begin{enumerate}
    \item \textbf{LCE-LCABA.} We derive the recursive algorithm integrating LCE within LCABA using non-serial dynamic programming to solve the GPLC problem. 
    \item \textbf{Detailed benchmarking.} LCE-LCABA is benchmarked for six mechanism families and two robots, and compared with LCABA, proxLTL and a dense projected solver.
    \item \textbf{Implementation.} We have developed an efficient implementation of LCE-LCABA in C++ within the open-source \pkg{Pinocchio} library~\cite{carpentier2019pinocchio}, exploiting sparsity within and between aggregate links. On Mini Cheetah in free flight, our LCE-LCABA reduces to LCE-ABA and runs $5.2\times$ faster than the specialized implementation in \texttt{generalized\_rbda}. We plan to release the code after peer review.
\end{enumerate}

\section{Preliminaries}
\label{sec:preliminaries}

This section reviews the required background: the constrained dynamics problem and constraint formulations, followed by an overview of LCE-ABA and LCABA algorithms.

\subsection{Constrained dynamics problem}
\label{sec:constrained_dynamics_problem}

A general mechanism is modeled as a connectivity graph, with nodes representing rigid bodies and edges representing joints. Consider a spanning tree of this connectivity graph, which is a subgraph consisting of all the nodes and a subset of the edges, such that the subgraph is connected and acyclic. The joints absent in the spanning tree are termed \textit{cut joints}. Imposing the cut-joint motion constraints gives the following joint-space GPLC problem~\cite{bruyninckx2000gauss}:
\begin{equation}
    \label{eq:glpc_joint_space}
    \begin{aligned}
        \min_{\boldsymbol{\dot{\nu}}} & \quad \frac{1}{2} \Vert \boldsymbol{\dot{\nu}} - \boldsymbol{\dot{\nu}}_\mathrm{free} \Vert^2_{M(\mathbf{q})} \\
        \text{subject to} & \quad \text{motion constraints},
    \end{aligned}
\end{equation}
where $\boldsymbol{\dot{\nu}}_\mathrm{free} := M(\mathbf{q})^{-1} \left( \boldsymbol{\tau} - \mathbf{c}\left(\mathbf{q},\boldsymbol{\nu}\right) \right)$ is the unconstrained acceleration corresponding to the spanning tree. Here, $\mathbf{q} \in \mathcal{Q}$ is the joint configuration, $\boldsymbol{\nu} \in \mathcal{T}_\mathbf{q} \mathcal Q \simeq \mathbb{R}^n$ is the joint velocity, $M(\mathbf{q})$ is the JSIM, $\mathbf{c}(\mathbf{q},\boldsymbol{\nu})$ are the torques due to Coriolis, centrifugal and gravitational forces, and $\boldsymbol{\tau} \in \mathcal{T}^*_\mathbf{q} \mathcal Q \simeq \mathbb{R}^n$ are the spanning-tree joint torques.

\vspace{0.2cm}
\noindent \textbf{Explicit constraint formulation:} The motion constraints above can be formulated explicitly using independent coordinate velocities $\mathbf{y} \in \mathbb{R}^{n_f}$  as follows
\begin{equation}
    \label{eq:constraint_explicit}
    \boldsymbol{\dot{\nu}} = G(\mathbf{q})\mathbf{\dot{y}} + \mathbf{g}(\mathbf{q},\boldsymbol{\nu}),
\end{equation}
where $G(\mathbf{q}) \in \mathbb{R}^{n \times n_f}$ is the explicit constraint matrix, and $\mathbf{g}(\mathbf{q},\boldsymbol{\nu}) \in \mathbb{R}^n$ is the explicit constraint bias term. We assume that $G$ has full column rank and that \cref{eq:constraint_explicit} parametrizes all accelerations satisfying the embedded constraints. Thus $n_f$ provides independent coordinate DoFs before imposing any remaining constraints. Because the constraint-satisfying joint accelerations are explicitly parametrized in this formulation, the motion constraints can be imposed by substituting the right hand side of Eq.~\eqref{eq:constraint_explicit} in Eq.~\eqref{eq:glpc_joint_space}. When all constraints are explicitly formulated thus, this leads to an unconstrained optimization problem in the independent coordinates,
\begin{equation}
    \label{eq:glpc_independent_space}
    \begin{aligned}
        \min_{\mathbf{\dot{y}}} & \quad \frac{1}{2} \Vert G \mathbf{\dot{y}}  + \mathbf{g} - \boldsymbol{\dot{\nu}}_\text{free} \Vert^2_{M(\mathbf{q})}.
    \end{aligned}
\end{equation}
The first-order optimality condition gives
\begin{equation}
    \label{eq:glpc_independent_space_solution}
    \mathbf{\dot{y}} = \left( G^\top M G \right)^{-1} G^\top M \left( \boldsymbol{\dot{\nu}}_\text{free} - \mathbf{g} \right).
\end{equation}

\vspace{0.2cm}
\noindent \textbf{Implicit constraint formulation:}
The cut-joint motion constraints can also be formulated implicitly as
\begin{equation}
    \label{eq:constraint_implicit}
    J_c(\mathbf{q})\boldsymbol{\dot{\nu}} + \dot{J}_c(\mathbf{q})\boldsymbol{\nu} = \boldsymbol{a}_c(\mathbf{q},\boldsymbol{\nu}),
\end{equation}
where $J_c(\mathbf{q}) \in \mathbb{R}^{m \times n}$, $\boldsymbol{a}_c(\mathbf{q},\boldsymbol{\nu}) \in \mathbb{R}^m$ are the constraint Jacobian and the desired constraint accelerations respectively. If $J_c$ has full row rank, the mobility of the constrained system is $n-m$. This implicitly formulated motion constraint is imposed as a linear equality constraint in the GPLC problem in~\cref{eq:glpc_joint_space}, resulting in an equality-constrained strongly convex quadratic program~\cite{boyd2004convex}.

An explicit constraint formulation can be obtained from an implicit constraint formulation by computing a basis for the null space of $J_c$ and a particular solution of \cref{eq:constraint_implicit}. This is typically an expensive operation except for special cases such as gear submechanisms and four-bar linkages, for which the explicit constraint formulation can be derived analytically~\cite{jain2009recursive}. If the chosen parametrization becomes singular, one must change independent coordinates or treat the affected constraints implicitly.
In a mixed formulation, with $J_c$ and $\boldsymbol a_c$ referring to the remaining implicit constraints, substituting \cref{eq:constraint_explicit} into \cref{eq:constraint_implicit} gives the motion constraints
\[
 (J_cG)\mathbf{\dot y}=\boldsymbol a_c-\dot J_c\boldsymbol\nu-J_c\mathbf g.
\]

\subsection{GPLC in maximal coordinates}\label{sec:gplc_maximal}

GPLC can also be formulated at the link level. This is more suitable for deriving recursive algorithms with lower order computational complexity. Let the links and joints in the spanning tree be indexed via an ordered list $\mathcal{S} = \{1,2,\hdots,n_b\}$. The links are ordered such that the $i^\mathrm{th}$ link is connected to its parent link indexed by $\pi(i) < i$ via the $i^\mathrm{th}$ joint. Let the cut-joints be indexed by an ordered list $\mathcal{E} = \{n_b+1,n_b+2,\hdots,n_b+m_b\}$.
 The $0^\mathrm{th}$ link is the fixed ground link, $\bar{\mathbf a}_{\mathcal S}$ stacks the link accelerations, and the link-level GPLC problem~\cite{sathya2025LCABA} is
\begin{subequations}
    \label{eq:glpc_maximal}
    \begin{align}
        \min_{\boldsymbol{\dot{\nu}},\bar{\mathbf{a}}_\mathcal{S}} & \quad \sum_{i \in \mathcal{S}} \left\{ \frac{1}{2} \mathbf{a}_i^\top H_i \mathbf{a}_i - \mathbf{f}_i^\top \mathbf{a}_i - \boldsymbol{\tau}_i^\top \boldsymbol{\dot{\nu}}_i \right\} \\
        \text{subject to} & \quad \mathbf{a}_i = \mathbf{a}_{\pi(i)} + S_i \boldsymbol{\dot{\nu}}_i + \mathbf{a}_{b,i}, \quad  i \in \mathcal{S}, \label{eq:glpc_maximal_joint_recurrence} \\
        & \quad K_i^1 \mathbf{a}_{l^1_i} + K_i^2 \mathbf{a}_{l^2_i} = \mathbf{k}_i, \quad i \in \mathcal{E}, \label{eq:glpc_cut_joint_constraint} \\
        & \quad \mathbf{a}_0 = -\mathbf{a}_\mathrm{grav}, \label{eq:glpc_ground_link_constraint}
    \end{align}
\end{subequations}
where $\mathbf{a}_i \in \mathbb{M}^6$, $H_i \in \mathbb{S}_{++}^6$ and $\mathbf{f}_i \in \mathbb{F}^6$  are the $i^\mathrm{th}$ link's spatial acceleration, spatial inertia matrix expressed as a symmetric positive definite matrix, and the net spatial force acting on the $i^\mathrm{th}$ link due to external forces and bias forces, $\mathbf{f}_i=\mathbf f_i^{\rm ext}-\mathbf{v}_i \times^* H_i \mathbf{v}_i$, where $\mathbf v_i$ is the spatial velocity.
The term $\boldsymbol{\tau}_i \in \mathbb{R}^{n_i}$ is the $i^\mathrm{th}$ joint's torque. The matrix $S_i \in \mathbb{R}^{6 \times n_i}$ is the motion subspace matrix whose columns span the $i^\mathrm{th}$ joint's motion subspace. The constraints in~\cref{eq:glpc_maximal_joint_recurrence} and~\cref{eq:glpc_cut_joint_constraint} correspond to the spanning-tree joint recurrence relation and the implicitly formulated cut joint constraints, respectively. Cut joint $i$ acts on links $l_i^1,l_i^2$ through matrices $K_i^1,K_i^2$ with desired constraint acceleration $\mathbf k_i$. The term $\mathbf{a}_{b,i} := \mathbf{v}_i \times (S_i \boldsymbol{\nu}_i)+\mathbf c_{J,i}$ denotes the bias acceleration, where $\mathbf c_{J,i}$ accounts for changes in $S_i$ in the joint frame. A uniform gravity field $\mathbf{a}_\mathrm{grav}$ is added to all links by constraining the base link's acceleration in~\cref{eq:glpc_ground_link_constraint} to efficiently account for each link's weight~\cite{brandl1986very}.

\subsection{LCE-ABA}
\label{sec:lce_aba}

We now review LCE-ABA~\cite{jain2009recursive}, which embeds the explicit constraint formulation within ABA. LCE-ABA is particularly efficient for local loops resulting in a best-case complexity of $O(n+m)$. Our notation closely follows the expository LCE-ABA treatment in~\cite{chignoli2023DP}, except for expressing all the quantities in world coordinates, which simplifies both the derivation and the implementation. The key idea is to aggregate all the links and joints coupled via loops into an aggregate link such that a general mechanism is transformed into a tree of aggregate links.
Chignoli et al.~\cite{chignoli2024urdf} automate this grouping.
Let the aggregate links be indexed via an ordered list $\mathcal{C} = \{1,2,\hdots,n_c\}$, where the $i^\mathrm{th}$ aggregate link is connected to its parent aggregate link indexed by $\bar\pi_i < i$ via the $i^\mathrm{th}$ aggregate joint.

Most of the work in the LCE-ABA derivation corresponds to developing aggregate link quantities analogous to the link level quantities to obtain a GPLC formulation at the aggregate link level similar to~\cref{eq:glpc_maximal}. Let the set $\mathcal{C}_i$ index the links aggregated into the $i^\mathrm{th}$ aggregate link, with $n_i^c=|\mathcal C_i|$. For ground, $\mathcal C_0=\{0\}$ and $n_0^c=1$. Aggregate quantities carry an overbar and are indexed directly by $i$. The aggregated joint states and torques for the $i^\mathrm{th}$ aggregate link are defined as
\begin{equation}
    \label{eq:aggregate_joint_torque}
    \mathbf{\bar{q}}_i := \mathrm{stack}\left( \left\{ \mathbf{q}_k\right\}_{k \in \mathcal{C}_i} \right);  \,  \, \boldsymbol{\bar{\tau}}_i := \mathrm{stack}\left( \left\{ \boldsymbol{\tau}_k\right\}_{k \in \mathcal{C}_i} \right).
\end{equation}

The motion constraints comprising the $i^\mathrm{th}$ aggregate link are formulated explicitly as 
\begin{equation}
    \label{eq:aggregate_constraint_explicit}
    \boldsymbol{\dot{\bar{\nu}}}_i = G_i \mathbf{\dot{y}}_i + \mathbf{g}_i.
\end{equation}
Let $\{\Pi_i\}=\left\{\pi(j)\mid j\in\mathcal C_i\right\}\setminus\mathcal C_i$ identify the unique parent link (regular link, not aggregate link) of the $i^\mathrm{th}$ aggregate link, and define the relative velocity of all the constituent links within the aggregate link with respect to (w.r.t.) the parent link $\Pi_i$ as
\begin{equation}
    \mathbf{\bar{v}}_i^\mathcal{J} := \mathrm{stack} \left( \left\{ \mathbf{v}_k - \mathbf{v}_{\Pi_i} \right\}_{k \in \mathcal{C}_i} \right).
\end{equation}
Similarly, the relative acceleration of all the constituent links of the $i^\mathrm{th}$ aggregate link w.r.t. the parent link is defined as
\begin{equation}
    \mathbf{\bar{a}}_i^\mathcal{J} := \mathrm{stack} \left( \left\{ \mathbf{a}_k - \mathbf{a}_{\Pi_i} \right\}_{k \in \mathcal{C}_i} \right).
\end{equation}

We wish to define an aggregate joint's motion subspace matrix and aggregate bias acceleration such that the relation
\begin{equation}
    \label{eq:aggregate_joint_motion_subspace}
    \mathbf{\bar{a}}_i^\mathcal{J} = \bar{S}_i \mathbf{\dot{y}}_i + \mathbf{\bar{a}}_{b,i},
\end{equation}
holds.  We first relate $\mathbf{\bar{v}}_i^\mathcal{J}$ to the joint velocities $\boldsymbol{\bar{\nu}}_i$ as follows
\begin{equation}
    \label{eq:aggregate_joint_velocity}
    \mathbf{\bar{v}}_i^\mathcal{J} = {^{\mathcal{J}}}X_{\Pi_i} \mathrm{stack} \left( \left\{ S_k \boldsymbol{\nu}_k \right\}_{k \in \mathcal{C}_i} \right),
\end{equation}
where $ {}^{\mathcal J}X_{\Pi_i}$ is block lower triangular in parent-before-child order. For links $k,j\in\mathcal C_i$, block $(k,j)$ is $I_6$ if $j=k$ or $j$ is an ancestor of $k$, and zero otherwise. Applying the same rule, we can relate $\mathbf{\bar{a}}_i^\mathcal{J}$ to the joint accelerations $\boldsymbol{\dot{\bar{\nu}}}_i$ as follows
\begin{subequations}
    \label{eq:aggregate_joint_acceleration}
    \begin{align}
    \mathbf{\bar{a}}_i^\mathcal{J} & = {^{\mathcal{J}}}X_{\Pi_i} \mathrm{stack} \left( \left\{ S_k \boldsymbol{\dot{\nu}}_k + \mathbf{a}_{b,k} \right\}_{k \in \mathcal{C}_i} \right), \\
     & = \bar{S}_i \mathbf{\dot{y}}_i + \mathbf{\bar{a}}_{b,i},
    \end{align}
\end{subequations}
where $\bar{S}_i := {^{\mathcal{J}}}X_{\Pi_i} \mathrm{diag}\left(\left\{S_k\right\}_{k \in \mathcal{C}_i}\right)G_i$ and $\bar{\mathbf{a}}_{b,i} := {^{\mathcal{J}}}X_{\Pi_i} \left( \mathrm{stack} \left( \left\{ \mathbf{a}_{b,k} \right\}_{k \in \mathcal{C}_i} \right) + \mathrm{diag}\left(\left\{S_k\right\}_{k \in \mathcal{C}_i}\right) \mathbf{g}_i \right)$.

The aggregate link's inertia matrix and force vector are defined as
\begin{equation}
    \label{eq:aggregate_inertia_matrix}
    \bar{H}_{i} := \mathrm{diag}\left(\left\{H_{k}\right\}_{k \in \mathcal{C}_i}\right),\quad
    \mathbf{\bar{f}}_i := \mathrm{stack}\left(\left\{ \mathbf{f}_k \right\}_{k \in \mathcal{C}_i}\right).
\end{equation}
Analogously to the link-level formulation, the resultant aggregate joint torque due to the forces $\mathbf{\bar{f}}_i$ is $\bar{S}_i^\top \mathbf{\bar{f}}_i$. Using the relative acceleration equation in~\cref{eq:aggregate_joint_motion_subspace} w.r.t. the parent link $\Pi_i$, the acceleration recurrence relation between the parent aggregate link and child aggregate link is
\begin{equation}
    \label{eq:aggregate_joint_recurrence}
    \mathbf{\bar{a}}_i = {}^i\bar X_{\bar\pi_i} \mathbf{\bar{a}}_{\bar\pi_i} + \bar{S}_i \mathbf{\dot{y}}_i + \mathbf{\bar{a}}_{b,i},
\end{equation}
where ${}^i\bar X_{\bar\pi_i} \in \mathbb{R}^{6n^c_i \times 6n^c_{\bar\pi_i}}$ has a single nonzero block column, indexed by $\Pi_i \in \mathcal{C}_{\bar\pi_i}$, equal to $\mathrm{stack} \left( \left\{ I_6 \right\}_{k \in \mathcal{C}_i} \right)$. The GPLC formulation at the aggregate link level is
\begin{subequations}
    \label{eq:glpc_aggregate}
    \begin{align}
        \min_{\boldsymbol{\mathbf{\dot{y}}},\mathbf{\bar{a}}_{\mathcal{C}}} & \quad \sum_{i \in \mathcal{C}} \left\{ \frac{1}{2} \mathbf{\bar{a}}_i^\top \bar{H}_i \mathbf{\bar{a}}_i - \mathbf{\bar{f}}_i^\top \mathbf{\bar{a}}_i - \boldsymbol{\bar{\tau}}_i^\top G_i \mathbf{\dot{y}}_i \right\} \\
        \text{subject to} & \quad \mathbf{\bar{a}}_i = {}^i\bar X_{\bar\pi_i} \mathbf{\bar{a}}_{\bar\pi_i} + \bar{S}_i \mathbf{\dot{y}}_i + \mathbf{\bar{a}}_{b,i}, \, i \in \mathcal{C}, \label{eq:glpc_aggregate_joint_recurrence} \\
        & \quad \mathbf{\bar{a}}_0 = -\mathbf{a}_\mathrm{grav}. \label{eq:glpc_aggregate_ground_link_constraint}
    \end{align}
\end{subequations}

Note that the implicit motion constraints of the link-level GPLC formulation in~\cref{eq:glpc_cut_joint_constraint} need not be included in the aggregate link-level GPLC formulation in~\cref{eq:glpc_aggregate} because the constraints are already embedded via the explicit constraint formulation. Algebraically, the aggregate link-level formulation is analogous to a link-level unconstrained forward dynamics problem, and can be optimized recursively using dynamic programming~\cite{bellman1966dynamic} similarly to the ABA algorithm derivation in~\cite{vereshchagin1974computer,sathya_constrained_dynamics}. See~\cite{chignoli2023DP} for a detailed derivation of the LCE-ABA algorithm.

\subsection{Loop-constrained ABA}\label{sec:lcaba}

We now review loop-constrained ABA from~\cite{sathya2025LCABA}, which solves the link-level GPLC formulation in~\cref{eq:glpc_maximal} using the augmented Lagrangian method (ALM)~\cite{powell1969method,hestenes1969multiplier,nocedal2006numerical}. Since LCABA eliminates the constraints via substitution using the joint recurrence relation in~\cref{eq:glpc_maximal_joint_recurrence} and the ground link constraint in~\cref{eq:glpc_ground_link_constraint}, only the cut joint constraints are included in the Lagrangian function defined as
\begin{align}
    \label{eq:lagrangian_lcaba}
    \mathcal{L}(\boldsymbol{\dot{\nu}}, \bar{\mathbf{a}}_\mathcal{S}, \boldsymbol{\lambda}) := \sum_{i \in \mathcal{S}} \left\{ \frac{1}{2} \mathbf{a}_i^\top H_i \mathbf{a}_i - \mathbf{f}_i^\top \mathbf{a}_i - \boldsymbol{\tau}_i^\top \boldsymbol{\dot{\nu}}_i \right\} + \\
     \sum_{i \in \mathcal{E}} \boldsymbol{\lambda}_i^\top \left( K_i^1 \mathbf{a}_{l^1_i} + K_i^2 \mathbf{a}_{l^2_i} - \mathbf{k}_i \right) , \nonumber
\end{align}
where $\boldsymbol{\lambda}_i \in \mathbb{R}^{m_i}$ are the $i^\mathrm{th}$ cut joint constraint's Lagrange multipliers. The augmented Lagrangian function is defined as
\begin{equation}
    \label{eq:augmented_lagrangian_lcaba}
    \begin{split}
    \mathcal{L}^A(\boldsymbol{\dot{\nu}}, \bar{\mathbf{a}}_\mathcal{S}, \boldsymbol{\lambda}) := \, & \mathcal{L}(\boldsymbol{\dot{\nu}}, \bar{\mathbf{a}}_\mathcal{S}, \boldsymbol{\lambda}) + \\
    & \frac{\rho}{2} \sum_{i \in \mathcal{E}}  \left\Vert K_i^1 \mathbf{a}_{l^1_i} + K_i^2 \mathbf{a}_{l^2_i} - \mathbf{k}_i \right\Vert^2.
    \end{split}
\end{equation}
The penalty $\rho=1/\mu$ is the reciprocal of the solver's proximal parameter. The ALM solves the GPLC problem in~\cref{eq:glpc_maximal} by alternating between minimizing over the set $\mathcal T$ of primal variables satisfying \cref{eq:glpc_maximal_joint_recurrence,eq:glpc_ground_link_constraint} and updating the multipliers as follows
\begin{subequations}
    \label{eq:lcaba_primal_dual}
    \begin{align}
        \boldsymbol{\dot{\nu}}^{(k+1)}, \bar{\mathbf{a}}_\mathcal{S}^{(k+1)} &= \underset{(\boldsymbol{\dot{\nu}},\bar{\mathbf{a}}_\mathcal{S})\in\mathcal T}{\textbf{argmin}}  \quad \mathcal{L}^A\left(\boldsymbol{\dot{\nu}}, \bar{\mathbf{a}}_\mathcal{S}, \boldsymbol{\lambda}^{\left(k\right)}\right), \\
        \boldsymbol{\lambda}_i^{(k+1)}
        &= \boldsymbol{\lambda}_i^{(k)} + \rho \left( K_i^1 \mathbf{a}_{l^1_i}^{\left(k+1\right)} + K_i^2 \mathbf{a}_{l^2_i}^{\left(k+1\right)} - \mathbf{k}_i \right).
    \end{align}
\end{subequations}

While the dual updates in~\cref{eq:lcaba_primal_dual} are fairly straightforward and efficient, the primal updates are more involved. LCABA computes them using non-serial dynamic programming~\cite{aris1964discrete}, which accounts for the coupling between the primal variables that arises due to the cut joint constraints. A key LCABA insight is to define the optimal cost-to-go function at a leaf link indexed $i$ in the spanning tree as a function of $\mathbf{a}_i$ and the accelerations of the $i^\mathrm{th}$ link's neighbors through cut-joints denoted as $\mathbf{\bar{a}}_{\mathcal{N}_i}$, where $\mathcal{N}_i$ is the set of `neighboring' links.
The optimal cost-to-go function collecting the terms involving $\mathbf{a}_i$ is defined as
\begin{align}~\label{eq:lcaba_leaf_link_cost_to_go}
    V^*(\mathbf{a}_i,\mathbf{\bar{a}}_{\mathcal{N}_i}) := \frac{1}{2} \begin{bmatrix} \mathbf{a}_i \\ \mathbf{\bar{a}}_{\mathcal{N}_i} \end{bmatrix}^\top \begin{bmatrix} H_{i,i} & \bar{H}_{i,\mathcal{N}_i} \\ \bar{H}_{\mathcal{N}_i,i} & 0 \end{bmatrix} \begin{bmatrix} \mathbf{a}_i \\ \mathbf{\bar{a}}_{\mathcal{N}_i} \end{bmatrix} - \\ 
    \begin{bmatrix} \mathbf{f}_i \\ \mathbf 0 \end{bmatrix}^\top \begin{bmatrix} \mathbf{a}_i \\ \mathbf{\bar{a}}_{\mathcal{N}_i} \end{bmatrix}.\nonumber
\end{align}
$H_{i,i}$ is initialized with $H_i$ plus the quadratic penalty contribution, and the off-diagonal terms $\bar{H}_{i,\mathcal{N}_i}$ arise due to the quadratic penalty terms. Here $\mathbf f_i$ includes the linear terms from the augmented Lagrangian. 

Minimizing $V^*-\boldsymbol\tau_i^\top\boldsymbol{\dot\nu}_i$ over $\mathbf{a}_i$ and $\boldsymbol{\dot\nu}_i$ subject to \cref{eq:glpc_maximal_joint_recurrence} relates the optimal cost-to-go function above to a function involving the accelerations of the neighboring links $\mathcal N_i$ and the parent link $\mathbf{a}_{\pi(i)}$. This can couple the parent to the neighbors and the neighbors to each other.
At each dynamic programming (DP) step, a leaf link is chosen for elimination, and it can be shown inductively that the optimal cost-to-go function involving the leaf link and its neighbors' acceleration matches the form hypothesized in~\cref{eq:lcaba_leaf_link_cost_to_go} through the elimination process. After eliminating all the links in this manner, the optimal joint and link accelerations are computed in a forward sweep in reverse of the elimination order. This solves the first primal update in~\cref{eq:lcaba_primal_dual}. At fixed state and penalty, only the linear terms change with the multipliers, so subsequent primal updates can reuse the factorization and are efficient.

\section{LCE-LCABA Derivation}
\label{sec:LCE-LCABA}

This section derives the new LCE-LCABA algorithm, combining the advantages of both LCE-ABA and LCABA. Local loops will be embedded at the aggregate level using LCE, while the global loops will be formulated implicitly as motion constraints similarly to LCABA. We choose disjoint aggregates, each with one external parent link, and an ungrouped link forms a singleton with $G_i=I$ and $\mathbf g_i=\mathbf 0$. Substituting \cref{eq:aggregate_constraint_explicit} into \cref{eq:glpc_maximal} and ignoring the constant term $-\sum_i\boldsymbol{\bar\tau}_i^\top\mathbf g_i$ gives the following equivalent aggregate-level GPLC problem
\begin{subequations}
\begin{align}
    \underset{\mathbf{\bar{a}}, \mathbf{\dot{y}}}{\mathrm{\textbf{minimize}}} & \quad \sum_{i \in \mathcal{C}}^{} \left\{ \frac{1}{2} \mathbf{\bar{a}}_i^\top \bar{H}_i \mathbf{\bar{a}}_i - \mathbf{\bar{f}}_i^\top \mathbf{\bar{a}}_i - \boldsymbol{\bar{\tau}}_i^{\mathcal{J}\top} \mathbf{\dot{y}}_i \right\} \label{eq:GPLC-LCE-LCABA} \\
    \mathrm{\textbf{subject \ to}} & \quad \mathbf{\bar{a}}_i = {^i \bar{X}_{\bar{\pi}_i}} \mathbf{\bar{a}}_{\bar{\pi}_i} + \bar{S}_i \mathbf{\dot{y}}_i + \bar{\mathbf{a}}_{b,i}, \quad \forall i \in \mathcal{C} \label{eq:GPLC-LCE-LCABA-1} \\
    & \quad \bar{K}_i^1 \mathbf{\bar{a}}_{l_i^1} + \bar{K}_i^2 \mathbf{\bar{a}}_{l_i^2} = \mathbf{\bar{k}}_i, \quad \forall i \in \mathcal{E}_
    \mathcal{C} \label{eq:GPLC-LCE-LCABA-2} \\ 
    & \quad \mathbf{\bar{a}}_0 = -\mathbf{a}_{\mathrm{grav}} \label{eq:GPLC-LCE-LCABA-3},
\end{align}
\end{subequations}
where $\boldsymbol{\bar{\tau}}_i^{\mathcal{J}} := G_i^\top \boldsymbol{\bar{\tau}}_i$ is the generalized active force. The set $\mathcal{E}_\mathcal{C}$ indexes pairs of aggregates coupled by implicit constraints. The constraints in \cref{eq:GPLC-LCE-LCABA-1},~\cref{eq:GPLC-LCE-LCABA-2}, and~\cref{eq:GPLC-LCE-LCABA-3} correspond to aggregate-level acceleration recurrence equations, constraint equations and the gravity constraint, respectively.  $\bar{K}^1_i \in \mathbb{R}^{\bar{m}_i \times 6 n^c_{l_i^1}}$ and $\bar{K}^2_i \in \mathbb{R}^{\bar{m}_i \times 6 n^c_{l_i^2}}$ are the aggregate-level constraint matrices, and $\mathbf{\bar{k}}_i \in \mathbb{R}^{\bar{m}_i}$ is the desired constraint acceleration. These matrices stack all the implicitly formulated constraints between the links constituting the aggregate links $l_i^1$ and $l_i^2$.
Each block-row of $\bar{K}_i^1$ and $\bar{K}_i^2$ corresponds to a single link-level cut-joint with the non-zero column blocks corresponding to the links participating in the link-level constraints. 

The augmented Lagrangian for the problem above is 
\begin{align}
    \bar{\mathcal{L}}^A\left(\mathbf{\bar{a}}, \mathbf{\dot{y}}, \boldsymbol{\bar{\lambda}}\right) := & \sum_{i \in \mathcal{C}}^{} \left\{ \frac{1}{2} \mathbf{\bar{a}}_i^\top \bar{H}_i \mathbf{\bar{a}}_i - \mathbf{\bar{f}}_i^\top \mathbf{\bar{a}}_i - \boldsymbol{\bar{\tau}}_i^{\mathcal{J}\top} \mathbf{\dot{y}}_i \right\} + \nonumber\\
    & \sum_{i \in \mathcal{E}_\mathcal{C}}^{} \left\{ \begin{aligned}
        & \boldsymbol{\bar{\lambda}}_i^\top \left( \bar{K}_i^1 \mathbf{\bar{a}}_{l_i^1} + \bar{K}_i^2 \mathbf{\bar{a}}_{l_i^2} - \bar{\mathbf{k}}_i \right) \\
        & {}+ \frac{\rho}{2} \left\Vert \bar{K}_i^1 \mathbf{\bar{a}}_{l_i^1} + \bar{K}_i^2 \mathbf{\bar{a}}_{l_i^2} - \bar{\mathbf{k}}_i \right\Vert^2
    \end{aligned} \right\},
\end{align}
where the explicitly formulated constraints are not included since they are to be eliminated via substitution, similarly to LCABA and LCE-ABA. The aggregate-level GPLC problem is solved using the ALM, minimizing over the affine set $\mathcal A$ defined by \cref{eq:GPLC-LCE-LCABA-1,eq:GPLC-LCE-LCABA-3}. Denoting the left side of \cref{eq:GPLC-LCE-LCABA-2} minus $\mathbf{\bar k}_i$ by $\bar{\mathbf r}_i$, we start with zero multipliers and iterate
\begin{subequations}\label{eq:ALM-LCE-LCABA}
    \begin{align}
        (\mathbf{\bar{a}}^{(k+1)},\mathbf{\dot{y}}^{(k+1)}) &= \underset{(\mathbf{\bar a},\mathbf{\dot{y}})\in\mathcal A}{\mathrm{\textbf{argmin}}} \, \bar{\mathcal{L}}^A\left( \mathbf{\bar{a}}, \mathbf{\dot{y}}, \boldsymbol{\bar{\lambda}}^{\left(k\right)}\right), \\
        \boldsymbol{\bar{\lambda}}_i^{(k+1)} &= \boldsymbol{\bar{\lambda}}_i^{(k)} + \rho\bar{\mathbf r}_i^{(k+1)}.
    \end{align}
\end{subequations}    

Note the similarities with ALM update equations for LCABA in~\cref{eq:lcaba_primal_dual}. The primal subproblem is again solved using dynamic programming. Stack the implicit constraint residuals as $\bar K\mathbf{\bar a}-\mathbf{\bar k}$, absorbing the known ground acceleration into $\mathbf{\bar k}$. We update the aggregate inertia matrices and forces by adding the ALM penalty contributions $\rho\bar K^\top\bar K$ and $\bar K^\top(\rho\mathbf{\bar k}-\boldsymbol{\bar\lambda}^{(k)})$, respectively. Let $\mathcal N_i$ contain the remaining neighbors of $i$, including new connections formed during the algorithm. At a leaf aggregate link indexed $i$, we collect the terms involving the aggregate link acceleration $\mathbf{\bar{a}}_i$ as follows to define the cost-to-go function:
\begin{align}
\bar{V}^*_i(\mathbf{\bar{a}}_i, \mathbf{\bar{a}}_{\mathcal{N}_i}) := \frac{1}{2} \begin{bmatrix} \mathbf{\bar{a}}_i \\ \mathbf{\bar{a}}_{\mathcal{N}_i} \end{bmatrix}^\top \begin{bmatrix} \bar{H}_{i,i} & \bar{H}_{i,\mathcal{N}_i} \\ \bar{H}_{\mathcal{N}_i,i} & 0 \end{bmatrix} \begin{bmatrix} \mathbf{\bar{a}}_i \\ \mathbf{\bar{a}}_{\mathcal{N}_i} \end{bmatrix} - \\ \begin{bmatrix} \mathbf{\bar{f}}_i \\ 0 \end{bmatrix}^\top \begin{bmatrix} \mathbf{\bar{a}}_i \\ \mathbf{\bar{a}}_{\mathcal{N}_i} \end{bmatrix}. \nonumber  
\end{align}

Let $\mathcal U_i=\left(\left\{\bar\pi_i\right\}\cup\mathcal N_i\right)\setminus\{0\}$. Let $V_i^{\prime}$ accumulate all the terms depending only on $\mathbf{\bar a}_{\mathcal U_i}$.
Optimizing the cost-to-go function at the leaf aggregate link $i$ subject to \cref{eq:GPLC-LCE-LCABA-1} yields a function in terms of $\mathbf{\bar{a}}_{\bar{\pi}_i}$ and $\mathbf{\bar{a}}_{\mathcal{N}_i}$ which needs to be added to $V_i^{\prime}$. The resulting recurrence is
\begin{equation}~\label{eq:bellman_recurrence_relation}
    V_i^{\prime}(\mathbf{\bar a}_{\mathcal U_i}) \overset{+}{\gets} \underset{\substack{\mathbf{\bar{a}}_i, \mathbf{\dot{y}}_i\\\text{s.t. \eqref{eq:GPLC-LCE-LCABA-1}}}}{\mathrm{\textbf{min}}} \left\{ \bar V_i^*\left(\mathbf{\bar{a}}_i, \mathbf{\bar{a}}_{\mathcal{N}_i}\right) - \boldsymbol{\bar{\tau}}^\mathcal{J\top}_i \mathbf{\dot{y}}_i \right\}.
\end{equation}
To derive the minimizer of the right-hand side expression above, we eliminate $\mathbf{\bar{a}}_i$ using the recurrence relation in \cref{eq:GPLC-LCE-LCABA-1}. Expanding $\bar V_i^*$ and collecting the terms dependent on $\mathbf{\dot{y}}_i$ yields the following unconstrained quadratic program
\begin{multline}
    \underset{\mathbf{\dot{y}}_i}{\mathrm{\textbf{min}}} \quad \frac{1}{2} \mathbf{\dot{y}}_i^\top \bar{D}_i \mathbf{\dot{y}}_i \\
    {}- \left( \boldsymbol{\bar{\tau}}^{\mathcal{J}}_i + \bar{S}_i^\top \left( \begin{aligned}
        & \mathbf{\bar{f}}_i - \bar{H}_{i,\mathcal{N}_i} \mathbf{\bar{a}}_{\mathcal{N}_i} \\
        & {}- \bar{H}_{i,i} \left[ {^i\bar{X}_{\bar{\pi}_i}} \mathbf{\bar{a}}_{\bar{\pi}_i} + \mathbf{\bar{a}}_{b,i} \right]
    \end{aligned} \right) \right)^\top \mathbf{\dot{y}}_i ,
\end{multline}
where $\bar{D}_i := \bar{S}_i^\top \bar{H}_{i,i} \bar{S}_i$. The minimizer of the above expression is given by
\begin{equation}
    \label{eq:optimal_acceleration}
    \mathbf{\dot{y}}^*_i = \bar{D}_i^{-1} \left( \boldsymbol{\bar{\tau}}^{\mathcal{J}}_i + \bar{S}_i^\top \left( \begin{aligned}
        & \mathbf{\bar{f}}_i - \bar{H}_{i,\mathcal{N}_i} \mathbf{\bar{a}}_{\mathcal{N}_i} \\
        & {}- \bar{H}_{i,i} \left[ {^i\bar{X}_{\bar{\pi}_i}} \mathbf{\bar{a}}_{\bar{\pi}_i} + \mathbf{\bar{a}}_{b,i} \right]
    \end{aligned} \right) \right).
\end{equation}
Substituting the expression for $\mathbf{\dot{y}}_i$ back into the right-hand side of~\cref{eq:bellman_recurrence_relation} and matching the quadratic and linear coefficients of the cost-to-go function gives the updates
\begin{subequations}
\begin{align}
    & \bar{H}_{\bar{\pi}_i,\bar{\pi}_i} \overset{+}{\gets}  \, {^i\bar{X}_{\bar{\pi}_i}^\top} \bar{P}_i \bar{H}_{i,i} {^i\bar{X}_{\bar{\pi}_i}};~\label{eq:LCE-LCABA-ABI} \\
& \mathbf{\bar{f}}_{\bar{\pi}_i} \overset{+}{\gets}  \, {^i\bar{X}_{\bar{\pi}_i}^\top} \left( \bar{P}_i \left( \mathbf{\bar{f}}_i - \bar{H}_{i,i} \mathbf{\bar{a}}_{b,i} \right) - \bar{H}_{i,i} \bar{S}_i \bar{D}_i^{-1} \boldsymbol{\bar{\tau}}^{\mathcal{J}}_i \right) ;~\label{eq:LCE-LCABA-fbi} \\
& \bar{H}_{\bar{\pi}_i,\mathcal{N}_i} \overset{+}{\gets}  \, {^i\bar{X}_{\bar{\pi}_i}^\top} \bar{P}_i \bar{H}_{i,\mathcal{N}_i};~\label{eq:LCE-LCABA-ABN} \\
& \bar{H}_{\mathcal{N}_i,\mathcal{N}_i} \overset{-}{\gets}  \bar{H}_{\mathcal{N}_i,i} \bar{S}_i \bar{D}_i^{-1} \bar{S}_i^\top \bar{H}_{\mathcal{N}_i, i}^\top;~\label{eq:LCE-LCABA-coupling} \\
& \mathbf{\bar{f}}_{\mathcal{N}_i} \mathrel{\overset{-}{\gets}}  \, \bar{H}_{\mathcal{N}_i,i} \left[ \bar{P}_i^\top \mathbf{\bar{a}}_{b,i} + \bar{S}_i \bar{D}_i^{-1} \left( \boldsymbol{\bar{\tau}}^{\mathcal{J}}_i + \bar{S}_i^\top \mathbf{\bar{f}}_i \right) \right],~\label{eq:LCE-LCABA-fN}
\end{align}
\end{subequations}
where $\bar{P}_i := I_{6n_i^c} - \bar{H}_{i,i} \bar{S}_i \bar{D}_i^{-1} \bar{S}_i^\top$.  For $\bar\pi_i=0$, absorb $ {}^i\bar X_0\mathbf{\bar a}_0$ into $\mathbf{\bar a}_{b,i}$ in \cref{eq:LCE-LCABA-fN} and omit the parent updates.
The left-hand sides of the expressions above are assumed to be zero vectors or matrices of the appropriate size if they are not yet defined. Since the $i^\mathrm{th}$ aggregate link is eliminated, it should be removed from the neighbor sets of the aggregate links in $\mathcal{N}_i$ as follows:
\begin{equation}
    \mathcal{N}_{j} \gets \mathcal{N}_{j} \setminus \{i\}, \quad \mathrm{for} \, \, j \in \mathcal{N}_i.
\end{equation}
 From \cref{eq:LCE-LCABA-ABN,eq:LCE-LCABA-coupling}, it can be seen that the aggregate links in $\mathcal U_i$ get mutually coupled. Therefore, the neighbor sets of these aggregate links need to be updated as follows:
\begin{equation}
    \mathcal{N}_{j} \gets \mathcal{N}_{j} \cup \left( \mathcal U_i \setminus \left\{j\right\} \right), \quad \mathrm{for} \, \, j \in \mathcal U_i.
\end{equation}

Repeat the elimination step after choosing the next leaf aggregate link until only the ground link remains. In reverse elimination order, the independent and aggregate accelerations are recovered from \cref{eq:optimal_acceleration,eq:GPLC-LCE-LCABA-1}, then the joint accelerations from \cref{eq:aggregate_constraint_explicit}. The residuals determine the multiplier update in \cref{eq:ALM-LCE-LCABA}.

One major difference between LCE-LCABA and vanilla LCE-ABA is that the aggregate link inertia matrix $\bar{H}_{i,i}$ need not be block diagonal. For example, suppose two implicit constraints connect $j^\mathrm{th}$ aggregate link to distinct links indexed $a,b\in\mathcal C_i$. Eliminating $j^\mathrm{th}$ aggregate link can then couple the links indexed $a$ and $b$ through \cref{eq:LCE-LCABA-coupling}.
\subsection{Sparsity exploitation in LCE-LCABA}

Exploiting block sparsity of various terms in the LCE-LCABA algorithm is essential for computationally efficient implementation. This subsection briefly discusses these details.
We precompute the elimination order by repeatedly choosing a leaf with the fewest remaining neighbors similarly to LCABA. For bounded aggregate link sizes, eliminating the $i^\mathrm{th}$ aggregate link with $d_i=|\mathcal N_i|$ remaining neighbors costs $O(1+d_i^2)$ due to the pairwise updates in \cref{eq:LCE-LCABA-coupling}.

We evaluate $\bar S_i\mathbf y_i$ by a forward kinematic sweep with joint velocities $G_i\mathbf y_i$. Therefore, the matrices $^\mathcal{J} X_{\Pi_i}$ and $\mathrm{diag}(\{S_k\}_{k \in \mathcal{C}_i})$ are not explicitly constructed. Similarly, the matrix $^i\bar{X}_{\bar{\pi}_i}$ has a single non-zero block column corresponding to the $\Pi_i^\mathrm{th}$ link within the aggregate link $\bar{\pi}_i$. This structure is exploited while evaluating the acceleration recurrence relation in~\cref{eq:GPLC-LCE-LCABA-1}, aggregate link articulated body inertias in~\cref{eq:LCE-LCABA-ABI} and back-propagating aggregate link forces in~\cref{eq:LCE-LCABA-fbi}.

We exploit the sparsity within the articulated aggregate-link inertia $\bar{H}_{i,i}$ when computing $\bar{H}_{i,i}\bar{S}_i$,  $\bar{D}_i$, $\bar{H}_{i,i}\mathbf{\bar{a}}_{b,i}$ and $\bar{H}_{i,i}{}^i\bar X_{\bar\pi_i}\mathbf{\bar{a}}_{\bar{\pi}_i}$. The matrix $\bar{P}_i$ is never explicitly computed. In \cref{eq:LCE-LCABA-ABI,eq:LCE-LCABA-fbi,eq:LCE-LCABA-ABN}, it is pre-multiplied by ${}^i\bar{X}^\top_{\bar{\pi}_i}$. Therefore, the term ${}^i\bar{X}^\top_{\bar{\pi}_i}\bar{P}_i$ can be thought of as an operator left-multiplying a vector, that is internally implemented such that the block sparsity of these terms is exploited. The coupling inertia term with neighboring links $\bar{H}_{i,\mathcal{N}_i}$ has non-zero blocks only corresponding to the individual links in the $i^\mathrm{th}$ aggregate link that are coupled to the corresponding individual links in neighboring aggregate links $\mathcal{N}_i$, including through fill-in. Therefore, each neighbor edge also stores the individual link indices that are participating in the coupling.
Note that the inertial coupling is symmetric, $\bar H_{j,i}=\bar H_{i,j}^\top$, so only the upper block triangular matrices are computed.

\vspace{5pt}
\noindent \textbf{Parents as a neighbor:} When $\bar\pi_i\in\mathcal N_i$, \cref{eq:LCE-LCABA-ABN} contributes a block $B$ to the $(\Pi_i,b)$ sub-block of $\bar H_{\bar\pi_i,\bar\pi_i}$ for each $b\in\mathcal C_{\bar\pi_i}$ coupled to $i$. For $b\ne\Pi_i$, this contributes an off-diagonal block to $\bar H_{\bar\pi_i,\bar\pi_i}$. However, when $b=\Pi_i$ the update meant for an off-diagonal block goes to a diagonal block. To restore symmetry in this case, we need to add $B^\top$ to the same diagonal sub-block.

\section{Experiments}\label{sec:experiments}

This section describes the implementation and the benchmarking of the proposed algorithm.

\subsection{Benchmark protocol}

The LCE-LCABA algorithm is implemented in {\tt C++} in the \pkg{Pinocchio} library, and is benchmarked against state-of-the-art algorithms, LCABA~\cite{sathya2025LCABA} and proxLTL~\cite{carpentier2021proximal}, whose efficient implementations already exist within \pkg{Pinocchio}. We also implement the dense projected baseline. Given $G$ and $\mathbf g$ precomputed outside the timed solve, it computes and factors $G^\top M G$ for cases with only local loops. With implicit constraints it computes and factors $G^\top M G+\mu^{-1}(J_cG)^\top(J_cG)$, reusing the factor across iterations at a given state.
All the single-threaded timing benchmarks are performed on a workstation with an AMD Ryzen Threadripper PRO 7995WX CPU, with the executables compiled with {\tt Clang 22.1.8}, {\tt Eigen 3.4.0}, and the optimization flags \texttt{-O3 -march=native -DNDEBUG}.

We study six families of mechanisms. The first three are geared serial chains, geared balanced trees, and repeated four-bar mechanisms. The other three add a 6D weld between the terminal link and either ground or the second driven link for geared chains, or between ground and the end of a serial chain carrying four-bar modules.
Local gear and four-bar constraints are modeled with LCE, while the long-range 6D constraints are handled implicitly in LCE-LCABA.  In mechanisms without constraints handled implicitly, LCE-LCABA reduces to its direct LCE-ABA special case~\cite{jain2009recursive}.
For each size, we sample 64 states.
For these six families, iterative solvers use $\mu=10^{-5}$ and a residual tolerance of $10^{-9}$. In all timing experiments, including \cref{sec:native_robot_experiments}, we retain the fastest of five trials in seven rounds and report the median time across rounds.

\begin{figure*}[t]
    \centering
    \includegraphics[width=\textwidth]{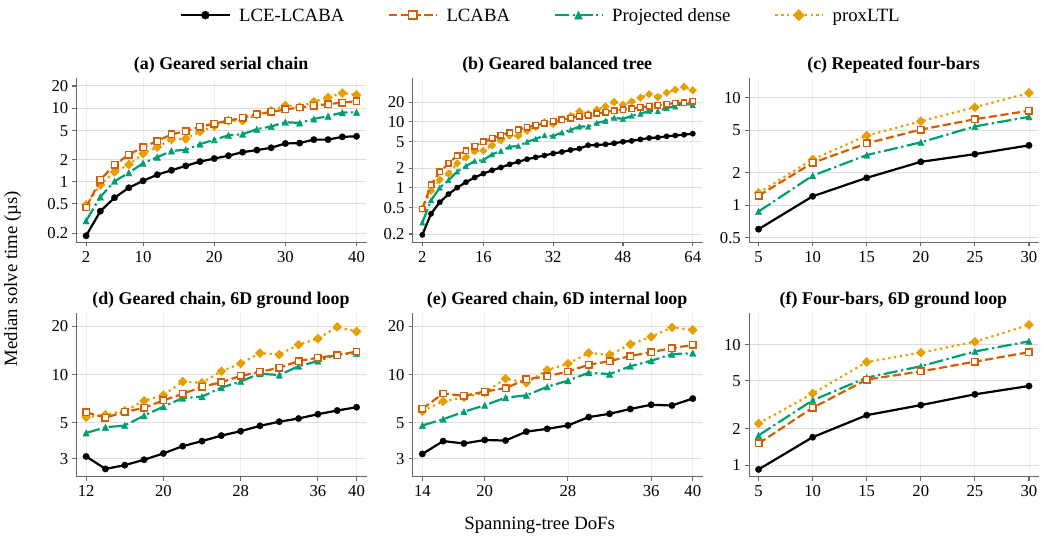}
    \caption{Median solve times over several mechanisms of increasing scale. The additional welds in panels (d)--(f) are modeled as implicit constraints, while the four-bar mechanisms and gears are modeled as explicit constraints using LCE. For the first three panels, LCE-LCABA reduces to the LCE-ABA special case~\cite{jain2009recursive}.}
    \label{fig:mandy-converged}
\end{figure*}

 \subsection{Computational scaling}

Computational scaling results are plotted in~\Cref{fig:mandy-converged}, where we observe LCE-LCABA to have the lowest median solve time at each size tested. For the geared mechanisms or repeated four-bar mechanisms (panels (a)--(c)) without long-range loops, the projected method is the fastest baseline at every size. Our LCE-ABA implementation eliminates the same local constraints while preserving the tree structure. Its median speedup over the projected method is $1.84\times$ across these 58 cases.
With long-range loops (panels (d)--(f)), the fastest baseline is the projected solver in 28 cases and LCABA in seven. The LCE-LCABA method achieves a median speedup of $\MixedFastestMedian$ over the fastest baseline at each size. At each size, speedup is the baseline median time divided by the LCE-LCABA median time. Across the 35 cases the median speedup over LCABA is $\MixedMedianSpeedup$. The median remains $2.12\times$ in the 34 cases where LCABA and LCE-LCABA have the same mean iteration count.

\Cref{tab:mandy-convergence} summarizes LCE-LCABA iteration counts for the 6D loop scenarios. The algorithm was found to converge from all the sampled configurations with the mean number of iterations being 3.34. The maximum iteration counts were 18, 16 and 7 for the terminal chain, internal chain and four-bar families, respectively.
The largest normalized error $\left\|\dot{\boldsymbol\nu}-\dot{\boldsymbol\nu}_{\rm ref}\right\|_\infty/\max\left(1,\left\|\dot{\boldsymbol\nu}_{\rm ref}\right\|_\infty\right)$ between the joint accelerations computed by the converged LCE-LCABA and the projected reference solve (tolerance $10^{-10}$) was found to be $1.03\times10^{-6}$ on the smallest terminal-loop chain. For the largest instance of each family the maximum was $3.80\times10^{-10}$.

\begin{table}[t]
    \centering
    \caption{Converged LCE-LCABA iteration statistics.  ``Worst P95'' is the
    largest per-scenario 95th percentile within a family; it is not a pooled
    percentile over states.}
    \label{tab:mandy-convergence}
    \footnotesize
    \setlength{\tabcolsep}{1.5pt}
    \begin{tabular*}{\columnwidth}{@{\extracolsep{\fill}}lrrrrr@{}}
        \toprule
        Family & Scen. & States & Mean & Worst P95 & Max.  \\
        \midrule
        Geared chain, terminal 6D & 15 & 960 & 3.33 & 14.85 & 18 \\
        Geared chain, internal 6D & 14 & 896 & 3.43 & 10.00 & 16 \\
        Four-bars, terminal 6D & 6 & 384 & 3.15 & 5.00 & 7  \\
        \midrule
        All looped scenarios & 35 & 2,240 & 3.34 & 14.85 & 18 \\
        \bottomrule
    \end{tabular*}
\end{table}

\newcommand{\NativeRobotBenchmarkFigure}{%
\begin{figure}[t]
  \begin{subfigure}[t]{0.24\textwidth}
    \centering\includegraphics[width=\linewidth]{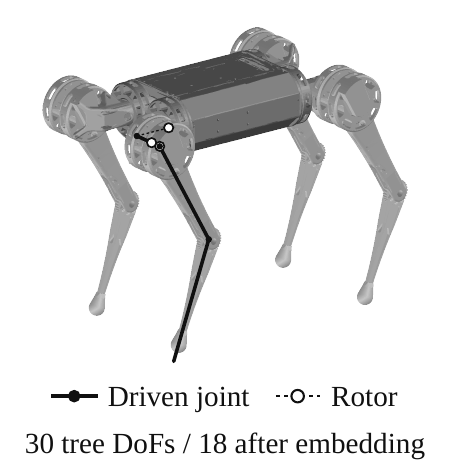}
    \caption{Mini Cheetah: Four legs with geared link--rotor transmissions.}
  \end{subfigure}\hfill
  \begin{subfigure}[t]{0.24\textwidth}
    \centering\includegraphics[width=\linewidth]{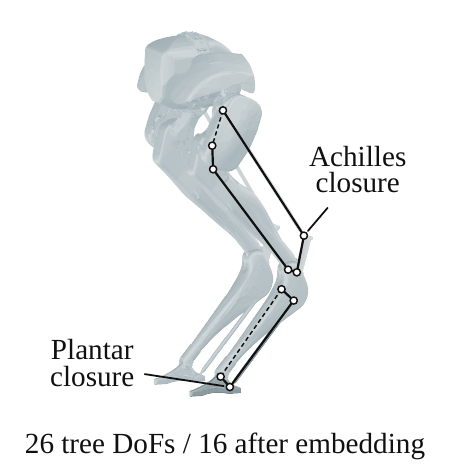}
    \caption{Cassie: Achilles (thigh) loop and plantar four-bar of each leg.}
  \end{subfigure}
  \caption{Local mechanisms embedded in the models.}
  \label{fig:native_robot_mechanisms}
\end{figure}}

\newcommand{\NativeArmatureFigure}{%
  \includegraphics[width=\linewidth]{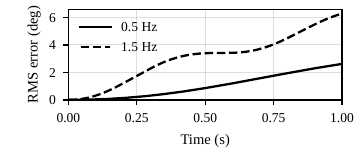}}

\subsection{Robot mechanisms}
\label{sec:native_robot_experiments}

\NativeRobotBenchmarkFigure

We now benchmark the algorithms on two representative robots: Mini Cheetah~\cite{chignoli2023recursive} and Cassie, shown in \Cref{fig:native_robot_mechanisms}. Both models have floating bases. We report $n_f$ before imposing foot constraints.
Mini Cheetah has three gear-driven joints per leg with ratios $(6,6,9.33)$, while Cassie~\cite{cassie_agility} has an `Achilles' loop with a spherical joint and a planar four-bar per leg.  
Each Mini Cheetah foot has a bilateral 3D point constraint with the ground. Including the rotors, the DoFs and independent DoFs are $(n,n_f)=(30,18)$. 

For Cassie, the spherical joint is approximated as a universal joint with two orthogonal revolute axes. Each foot-ground contact is imposed as a bilateral 6D constraint.
LCE eliminates the Achilles loops and the planar four-bars with $(n,n_f)=(26,16)$.

For each robot, we sample 256 states near a nominal stance and draw a random torque vector for each state. 
All solvers use a residual tolerance of $10^{-10}$. We use $\mu=10^{-4}$ for Mini Cheetah and $\mu=10^{-6}$ for Cassie, fixed across solvers for each robot. \Cref{tab:native_robot_timings} reports the median times.

LCE-LCABA achieves speedups of $\NativeCassieFloatingStanceSpeedup$ on Cassie and $\NativeMiniFloatingStanceSpeedup$ on Mini Cheetah over the closest baseline, LCABA. LCE-LCABA takes three iterations for each Mini Cheetah state and $\NativeCassieFloatingMeanIterations$ on average for Cassie (maximum $\NativeCassieFloatingMaxIterations$). The largest normalized acceleration error of LCE-LCABA relative to a direct solve of the reduced Karush--Kuhn--Tucker system is $1.71\times10^{-9}$.

\begin{table}[t]
  \caption{Median solve times ($\mu$s) for various methods on Mini Cheetah with gear mechanisms and the Cassie robot with its closed chains. LCE-LCABA embeds the gears and closed chains and handles the bilateral foot constraints implicitly.
  MC denotes Mini Cheetah. The ratio is the LCABA time divided by the LCE-LCABA time.}
  \label{tab:native_robot_timings}
  \centering
  \footnotesize\NativeRobotTimingTable
\end{table}

\subsection{Mini Cheetah in free flight and armature approximation}
\label{sec:rotor_accuracy}

In free flight, LCE-LCABA reduces to LCE-ABA. With explicit rotors, our median solve time is $3.07\,\mu$s versus $16.02\,\mu$s for the LCE-ABA implementation in \texttt{generalized\_rbda}~\cite{chignoli2023recursive} (commit \texttt{e68a6ec}), a $5.21\times$ speedup. Across 3,072 states, both implementations agree with the dense projected solve to within $2.5\times10^{-14}$ in normalized error over the 18 independent accelerations. In a separate test on a copy of \texttt{generalized\_rbda}, exploiting sparsity within aggregate links, specializing joint elimination and reusing temporary storage together closed approximately 86\% of the runtime gap. Expressing spatial quantities in world coordinates further simplifies the implementation.

\begin{figure}[!ht]
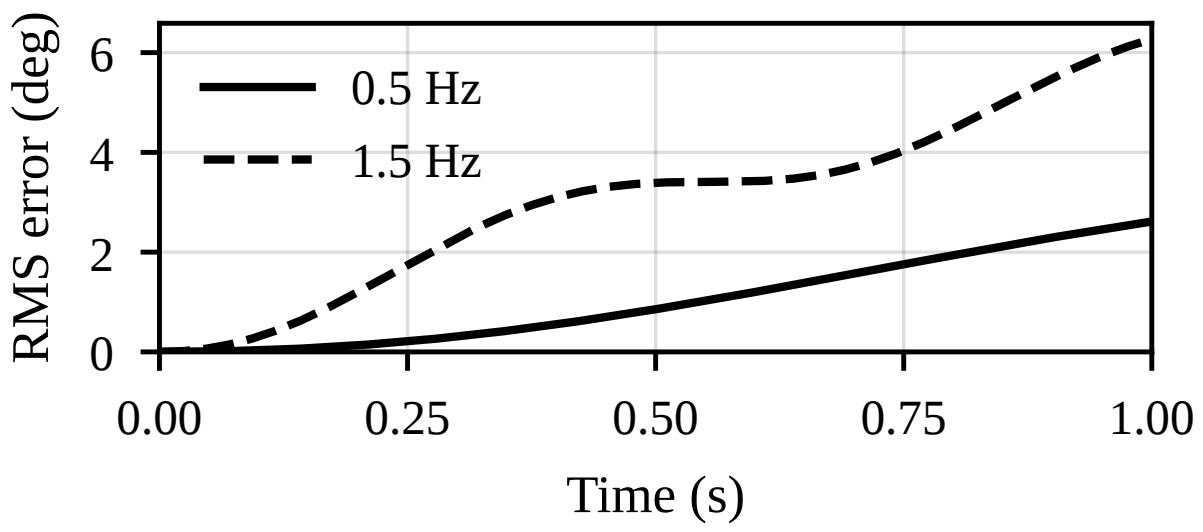

    \centering\NativeArmatureFigure
    \caption{RMS joint angle difference across 12 Mini Cheetah joints at each instant, comparing diagonal armature and explicit rotors under identical motor torques in free flight.}
    \label{fig:native_armature_trajectory}
\end{figure}
The diagonal armature approximation of geared dynamics uses one independent velocity per geared joint. It locks each rotor to its parent and adds the reflected inertia $r_j^2 I_{r,j}$ to the moving joint, where $I_{r,j}$ is the axial rotor inertia and $r_j$ is the gear ratio. The diagonal approximation omits the inertial coupling between rotor spin and parent motion.
We roll out both models in free flight for $1$\,s from identical initial states. At each integration stage, inverse dynamics of the explicit model gives the motor torques for prescribed harmonic joint motions at base frequencies of $0.5$ and $1.5$\,Hz, with the torso unactuated. For leg $\ell=0,\ldots,3$ and joint $j=0,1,2$, we prescribe $q_{\ell j}(t)=q_j^0+A_j\sin(2\pi f_jt+0.35\ell+0.25j)$, with $\mathbf q^0=(0,-0.5,0.85)$ and $\mathbf A=(0.12,0.20,0.15)$ in radians and $f_j=(1+0.13j)f$ for base frequency $f$. We apply the same torques to both models and perform fourth-order Runge--Kutta integration with a step of $0.25$\,ms. The resulting root mean square difference in joint angles averaged over 12 joints and 4,001 time samples is $1.32^\circ$ and $3.50^\circ$ at 0.5 and 1.5\,Hz, respectively. \Cref{fig:native_armature_trajectory} shows the discrepancy over time.

\section{Conclusion}  \label{sec:conclusion}

We proposed LCE-LCABA, a new recursive constrained forward dynamics algorithm that can handle both implicit and explicit constraints. Embedding local loops removes their constraint equations from every proximal iteration while retaining the dynamics of all constituent links. This required extending the aggregate link formulation of LCE-ABA to handle implicit constraints.
The proposed method is implemented in \pkg{C++} within the \pkg{Pinocchio} library. The median speedup over LCABA is $\MixedMedianSpeedup$ across 35 mixed-loop scenarios. The speedups on Mini Cheetah and Cassie in stance are $\NativeMiniFloatingStanceSpeedup$ and $\NativeCassieFloatingStanceSpeedup$, respectively. Large aggregates or dense coupling among the remaining loops can reduce the benefit of embedding.
LCE-LCABA extends naturally to the matrix-free Delassus operations of Sathya et al.~\cite{sathya2026matrixFreeDelassus}, with potential applications in contact-rich simulation of robots with closed-chain mechanisms~\cite{carpentier2021proximal,lidec2023contact,tsounis2026kamino} and beyond.

\section*{Acknowledgment}
We used Codex to help proofread and refine the manuscript, help implement the LCE-LCABA algorithm in C++, and write benchmark and plotting code for Section~IV.

This work was supported by the European Union’s Horizon
Europe research and innovation programme through the Marie
Skłodowska-Curie Postdoctoral Fellowship ExTRAORDiNary
(grant no. 101211945) and the ARTIFACT project (grant no.
101165695). Additional support was provided by the French
government through the “PR[AI]RIE-PSAI” AI Cluster
(ANR-23-IACL-0008), managed by the Agence Nationale
de la Recherche, and through the France 2030 Organic
Robotics Program (PEPR O2R).

Views and opinions expressed are those of the author(s) only and do not necessarily reflect those of the European Union or the European Commission. Neither the European Union nor the European Commission can be held responsible for them.

\IEEEtriggeratref{33}
\bibliographystyle{IEEEtran}
\bibliography{references}

\end{document}